\documentclass[lettersize,journal]{IEEEtran}
\usepackage{amsmath,amsfonts}
\usepackage{algorithmic}
\usepackage{algorithm}
\usepackage{array}
\usepackage[caption=false,font=normalsize,labelfont=sf,textfont=sf]{subfig}
\usepackage{textcomp}
\usepackage{stfloats}
\usepackage{url}
\usepackage{verbatim}
\usepackage{graphicx}
\usepackage{amssymb}
\usepackage{cite}
\usepackage{multirow}
\usepackage{xcolor}
\usepackage[table]{xcolor}
\usepackage{booktabs}
\usepackage{multirow}
\usepackage[
    colorlinks=true,
    citecolor=blue,  
    linkcolor=blue,  
    urlcolor=blue    
]{hyperref}

\begin{document}
\raggedbottom

\title{OVSQA: No-Reference Quality Assessment for Novel View Synthesis via Hierarchical Object-View-Scene Modeling}

\author{Jie Hao$^{\dagger}$, Shuo Yang$^{\dagger}$, Huiyu Duan$^{*}$,~\IEEEmembership{Member,~IEEE,} Long Tang, Guoquan Zheng, \\Jianbo Zhang, Yucheng Zhu, Yongming Han$^{*}$, Liang Yuan$^{*}$, and Guangtao Zhai,~\IEEEmembership{Fellow,~IEEE}
\thanks{$^{\dagger}$ Equal contribution. $^{*}$ Corresponding authors.}
\thanks{This work is supported in part by the National Natural Science Foundation of China under Grants 52675031.}
\thanks{Jie Hao, Huiyu Duan, Long Tang and Guangtao Zhai are with the School
of Information Science and Electronic Engineering, Shanghai Jiao Tong University, Shanghai 200240,
China (e-mail:sjtu5772066@sjtu.edu.cn; huiyuduan@sjtu.edu.cn; sjtu8126288@sjtu.edu.cn; zhaiguangtao@sjtu.edu.cn).}
\thanks{Shuo Yang is with the College
of Information Science and Technology, Beijing University of Chemical Technology, Beijing 100029, China, also with the School of Information and Cybersecurity, Ningxia University, Yinchuan 750021,
China (e-mail:yangs@buct.edu.cn).}
\thanks{Guoquan Zheng and Yongming Han are with the College
of Information Science and Technology, Beijing University of Chemical Technology, Beijing 100029, 
China (e-mail:zhenggq@buct.edu.cn; hanym@buct.edu.cn).}
\thanks{Yucheng Zhu and Liang Yuan are with the Institute of Cultural and Creative Indus
try, Shanghai Jiao Tong University, Shanghai 200240, 
China (e-mail:zyc420@sjtu.edu.cn; lyuan@sjtu.edu.cn).}
\thanks{Jianbo Zhang is with the School of Mechanical Engineering, Xinjiang University, Urumqi 830047, 
China (e-mail:zhangjianbo@xju.edu.cn).}}



\maketitle

\begin{abstract}
As novel view synthesis (NVS) becomes increasingly important for immersive experiences and 3D content creation, reliable scene quality assessment methods are essential for evaluating synthesized content and guiding reconstruction optimization. However, widely used spatial aggregation and view averaging methods can obscure distortions confined to individual objects or a small subset of views, weakening their influence on overall quality judgments. To address this issue, we propose OVSQA, a no-reference scene quality assessment framework that organizes quality information through hierarchical object-view-scene modeling. At the object-to-view level, the model captures local quality cues through object-region encoding and inter-region interaction, and then adaptively fuses them with global quality representation. At the view-to-scene level, learned view aggregation and distribution-aware residual correction incorporate inter-view quality variations and low-quality tail statistics into scene quality prediction. Extensive experiments demonstrate that OVSQA achieves state-of-the-art (SOTA) performance on benchmark datasets, while ablation studies confirm the effectiveness of the proposed components. Qualitative results show that with only scene-level supervision, the model can reveal local quality differences and assign higher aggregation weights to noticeably degraded views. Furthermore, we use predicted object quality to select associated 3D Gaussians for targeted optimization. Under the same additional iteration budget, this strategy yields larger foreground-instance PSNR gains than whole-scene optimization in most evaluated cases, highlighting the potential of quality assessment to guide reconstruction optimization.
\end{abstract}


\section{Introduction}
\IEEEPARstart{N}{ovel} View Synthesis (NVS) aims to generate realistic scene images from novel viewpoints given a set of input images and camera poses\cite{mildenhall2021nerf, kerbl20233d, duan2022augmented}. Recently, NVS has shown practical applications in content creation, immersive visualization, and 3D reconstruction, thus assessing the perceptual quality of an entire synthesized scene becomes increasingly important\cite{hao2025mm, zheng2026robust, duan2022confusing, zheng2023review, zheng2026hcm}. Unlike single-image quality assessment, scene quality assessment (SQA) must integrate evidence from multiple rendered views to characterize the overall viewing experience. Moreover, in practical applications, reference images at the target viewpoints are often unavailable, thus a reliable no-reference (NR) evaluator is generally required to predict a continuous scene-level quality score without requiring reference images and provide useful feedback for reconstruction and rendering optimization\cite{martin2024nerf, duan2022saliency, liu2025hygma, liu2026stage}.

\begin{figure}[tbp]
    \centering
    \includegraphics[width=0.45\textwidth]{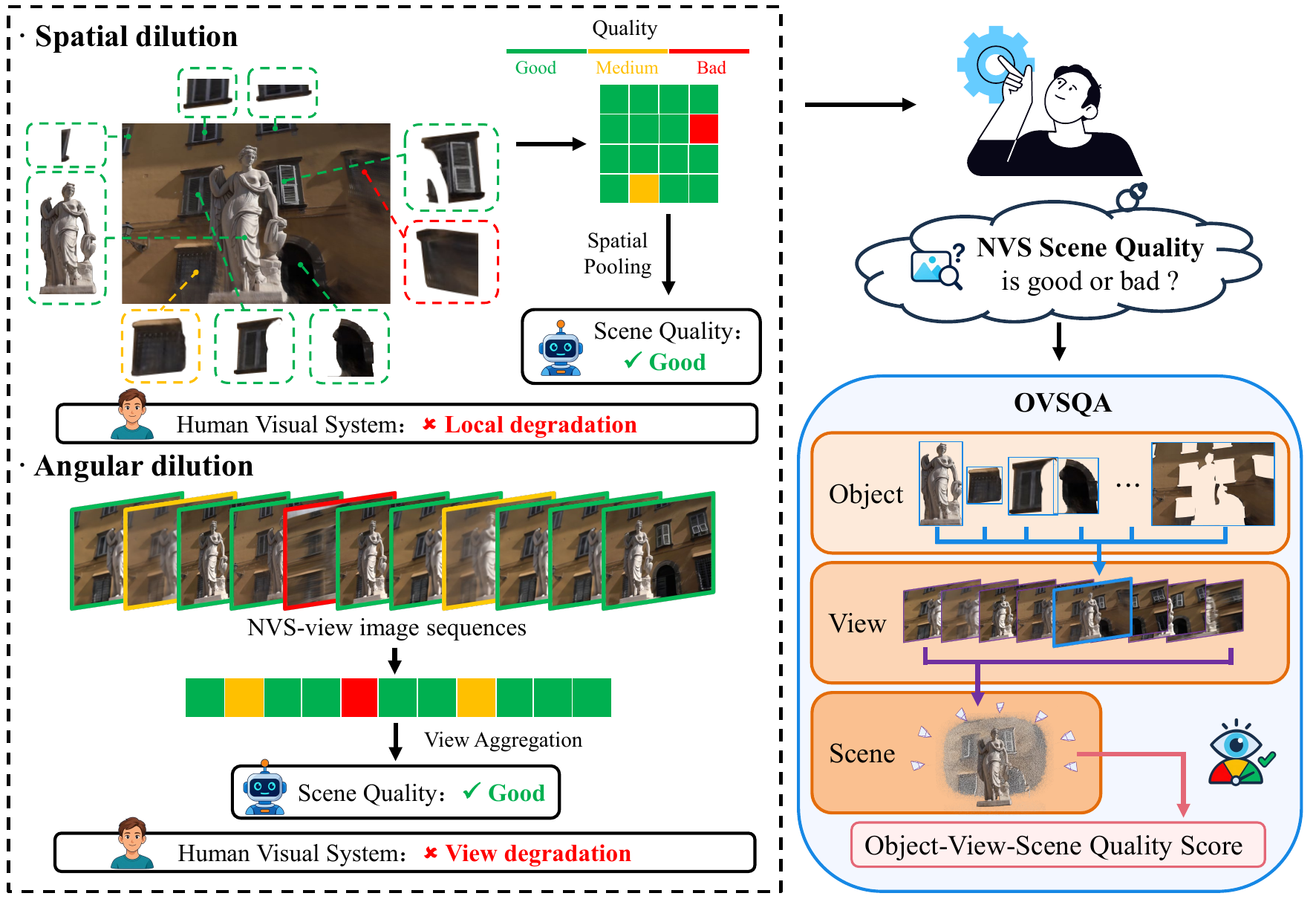}
    \caption{Spatial aggregation may dilute localized degradation within a rendered view, while uniform view averaging may weaken the influence of a small number of degraded views. OVSQA organizes quality evidence through an object-view-scene hierarchy, combining local object information, global context, and view-quality distribution cues for scene quality assessment.}
    \label{Fig_1_Intr}
\end{figure}

A central challenge in quality assessment for NVS is that distortions in synthesized scenes are often unevenly distributed across both spatial regions and viewpoints. Floating artifacts, blurred textures, and reconstruction errors can affect only individual objects or become visible from a limited set of viewing directions. As illustrated in Fig. \ref{Fig_1_Intr}, these degradations can be weakened by two aggregation operations, \textit{i.e.}, spatial pooling may obscure local distortions within a view, while uniform view averaging may suppress the influence of a small number of degraded views. We refer to this effect as spatial-angular dilution. Consequently, quality assessment for novel-view synthesis cannot simply be reduced to independently scoring each rendered frame and then averaging the results. Effective NVS quality assessment metrics require joint consideration of local degradations, their variation between viewpoints, and the global appearance of the scene.

Existing quality assessment approaches only partially address these requirements. Full-reference (FR) metrics,  such as PSNR \cite{wang2009mean}, SSIM \cite{wang2004image}, and LPIPS \cite{zhang2018unreasonable} compare rendered images with ground-truth references, limiting their applicability when reference images at target viewpoints are unavailable. General-purpose NR image assessment methods avoid this dependency \cite{ke2021musiq, yang2022maniqa, mittal2012no, chen2024topiq, wu2023q, wang2023exploring, FineVQ, 10706861, Tang_2026_CVPR, tang2026lifeiqaboostingblindimage}, but directly averaging these scores can mask the impact of severe artifacts that are visible only in a few views. Recent NVS methods have further explored view-level and point-level analysis \cite{qu2024nerf}, self-supervised scene representation \cite{qu2025nvs}, or original Gaussian modeling \cite{wan2026perceptual}, providing richer cues for SQA. However, evaluation methods that simultaneously preserve local evidence of object regions, account for the influence of a small number of low-quality viewpoints during aggregation, and rely solely on rendering results, still require further research. 

In NVS, segmentation links image regions across views to individual objects in a reconstructed scene. Especially, Gaussian Grouping~\cite{GaussianGrouping} groups 3D Gaussian primitives that belong to the same object by learning identity features using 2D segmentation masks and spatial consistency constraints, supporting object-level editing and related tasks. Although it does not address the problem of quality assessment, it inspires two general principles: 1. perceptual evidence in a synthesized scene should not be treated as a uniformly distributed pixel signal, but rather organized around objects, background regions, and the visibility of these contents across different viewpoints, 2. the reconstruction of a scene by Gaussian primitives should conform to correctness in terms of both physical structure and scene semantics. 

To this end, we propose \textbf{OVSQA}, a no-reference novel view synthesis quality assessment framework that progressively integrates quality evidence through an object-view-scene hierarchy, as illustrated in Fig. \ref{Fig_1_Intr}. At the object level, the model encodes selected object regions and the remaining background, capturing local appearance and structural cues through intra-region spatial modeling and inter-region interaction. At the view level, object-region representations are adaptively fused with whole-image representations, enabling local degradations to participate in quality judgment in conjunction with scene context. At the scene level, learned view aggregation is complemented by distribution-aware residual correction, which incorporates inter-view quality variations and low-quality tail statistics. This design preserves information from degraded views that might otherwise be obscured during aggregation. The framework is trained using scene-level quality supervision and predicts a continuous perceptual quality score from rendered images and their derived regions, without requiring aligned reference images, camera poses, or underlying 3D representations. Beyond scene quality prediction, we use OVSQA's object-level scores to select instances for refinement. We then map the selected instances to their corresponding 3D Gaussians for targeted optimization. Under the same additional iteration budget, this strategy yields larger foreground-instance PSNR gains than whole-scene optimization in most evaluated cases.

Our contributions are as follows.
\begin{itemize}
    \item We apply the idea of Gaussian Grouping to the field of quality assessment for the first time, distilling spatial-angular dilution into a key problem in NVS scene-level quality assessment in order to model local distortions and their cross-viewpoint distribution for overall perceptual quality judgment.
    \item We propose OVSQA, which incorporates object-region evidence, global appearance, and low-quality viewpoint information into a unified prediction framework through object-view-scene hierarchical modeling, relying solely on rendered images for continuous scene quality assessment.
    \item We further explore using scene quality prediction as perceptual feedback for rendering optimization, enabling quality assessment to participate in optimization decisions during the rendering process. This aims to improve the trade-off between perceptual quality and computational cost and to expand its application value in efficient, high-quality NVS rendering.
    \item We evaluate our method on five NVS quality datasets with subjective labels, achieving SOTA performance on all of them. We also demonstrate the effectiveness of the method through qualitative and quantitative experiments.
\end{itemize}

\section{Related work}

\subsection{NVS Quality Assessment}
The NVS quality assessment requires consideration of both the visual fidelity of individual views and the quality variations between viewpoints. FR methods, such as PSNR \cite{wang2009mean}, SSIM \cite{wang2004image}, and LPIPS \cite{zhang2018unreasonable}, are based on ground-truth (GT) images at the target viewpoints, limiting their applicability when references are unavailable. General-purpose NR methods, such as MUSIQ \cite{ke2021musiq}, can predict the quality of individual images, but their single-image formulation does not explicitly model quality differences between views. In a manner with relax reference alignment requirements, CrossScore \cite{wang2024crossscore} employs cross-attention to compare a test image with multiple views of the same scene, while NOVA \cite{ghildyal2026non} performs non-aligned reference quality assessment through contrastive learning and adapted DINOv2 features. These methods enable quality assessment using non-aligned references, but still require reference views of the same scene \cite{wang2026assessment, min2024perceptual}.

For NR-SQA, NeRF-NQA \cite{qu2024nerf} combines view-level and 3D point-level analyzes, incorporating camera poses to model spatial and angular quality. NVS-SQA \cite{qu2025nvs} learns quality representations through self-supervision and integrates multi-view information through multi-scale feature extraction and angular-domain feature fusion. For 3D Gaussian Splatting (3DGS) \cite{kerbl20233d} content, GSOQA \cite{wan2026perceptual} directly extracts spatial and photometric cues from native Gaussian primitives, while MUGSQA \cite{chen2026mugsqa} establishes subjective assessment protocols and benchmarks that account for multiple viewing distances and uncertainty in input conditions. These studies extend quality assessment beyond image similarity to encompass cross-view relationships, 3D structure, and multiple dimensions of perceptual quality.

We propose OVSQA, which assesses scene quality solely from rendered outputs while accounting for the spatial distribution of local degradations and their heterogeneity across views. This design mitigates the dilution of quality evidence from locally degraded regions and a small number of low-quality views during aggregation.

\subsection{3D Instance Grouping}
Decomposing an image into meaningful regions, segmentation is the foundation for recognition, analysis, editing, measurement, and decision-making, and serves as a bridge linking low-level pixels to high-level semantics. Based on Mask R-CNN \cite{R-CNN}, SAM \cite{SAM} predicted objects through bounding boxes, binary masks, and identity encoding by improving spatial alignment between pixel-level features and the original image, establishing the basic paradigm of instance segmentation. In 3D tasks, PointGroup \cite{PointGroup} predicts semantic categories for each point by clustering the points in the original coordinate space and in the offset target-view coordinate space, while SoftGroup \cite{SoftGroup} generates high-recall instance candidates by associating points with multiple latent semantic categories using relaxed semantic judgments and performs top-down instance refinement and classification. Instance grouping is also an effective method for addressing the discrete problem of Gaussian rendering, and encourages that the Gaussian primitives at correct, physically meaningful positions should be used to describe objects, rather than spatially incorrect ones that render well to achieve "visual deception". The Gaussian Grouping \cite{GaussianGrouping}, SAI3D \cite{SAI3D} and Segment Any 3D Gaussians (SAGA) \cite{SAGA} provides strong prior support. These works focus on basic image instance segmentation and mask-region editing tasks, while the correlation between local quality and full-scene quality evaluation after instance partitioning, as well as evaluation-based local optimization tasks, remain to be  explored. Both tasks can improve 3D reconstruction efficiency and optimize the allocation of computational resources based on human subjective observation habits.

\begin{figure*}[htbp]
    \centering
    \includegraphics[width=1\textwidth]{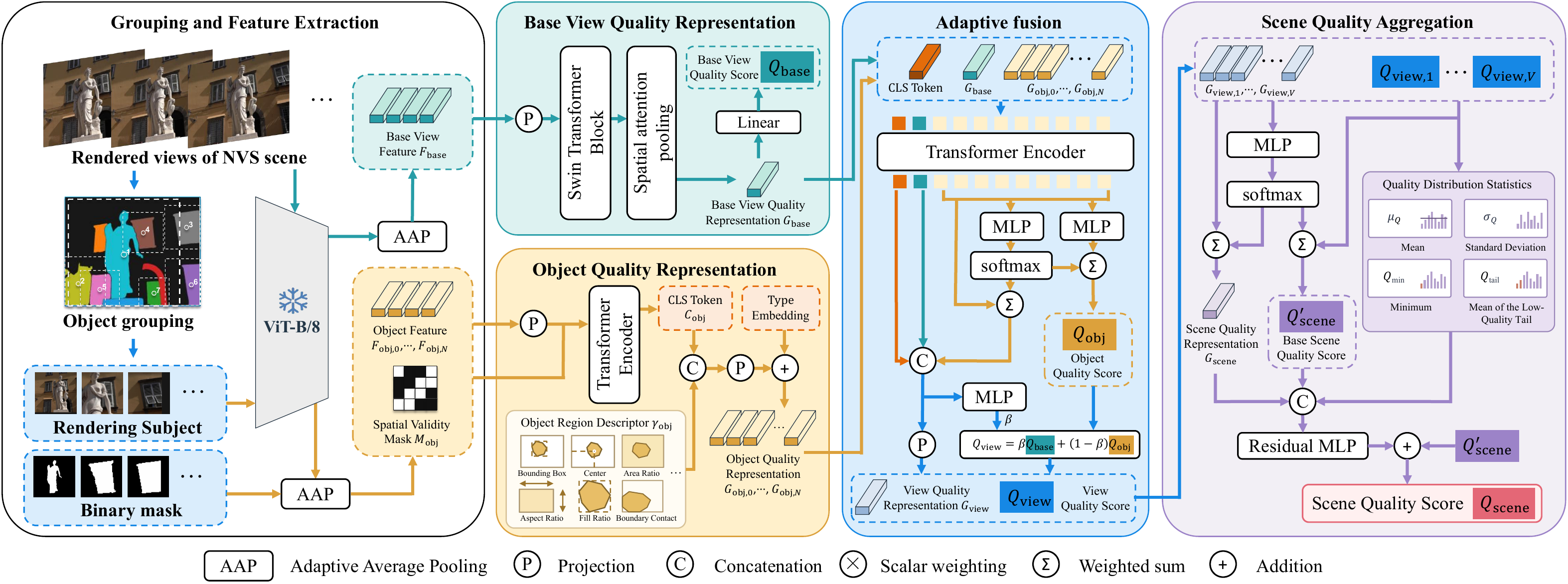}
    \caption{Overview of the proposed OVSQA framework. Rendered views are grouped into object regions and an aggregated background region, and a frozen ViT extracts global and regional features. The global and object branches model complementary quality information, which is adaptively fused to produce view-level features and scores. Learned view aggregation and distribution-aware residual correction yield the scene quality score. The framework is trained using only scene-level quality labels.}
    \label{Fig_2_pip}
\end{figure*}

\section{Method}
This section introduces OVSQA, a NR-SQA framework for NVS scenes. The framework shown in Fig. \ref{Fig_2_pip} organizes quality evidence through an object–view–scene hierarchy, preserves local degradation cues, and characterizes the uneven distribution of these cues across different viewpoints. Within a single rendered view, object grouping organizes visual evidence into object regions and an aggregated background region; the region branch models interactions among groups, while the base view branch captures overall visual appearance. Their predictions are adaptively fused to obtain a view-level quality estimate. At the cross-view level, the model combines learned attention with quality distribution statistics that include low-quality tail information to predict a continuous scene-level quality score.

\subsection{Render-Space Grouping and Feature Extraction}
We construct two complementary types of input for OVSQA model: whole-image representations preserving scene context and independently encoded object representations describing local appearance. Based on the results of grouping, we organize the content in each rendered view into at most N selected object regions and one aggregated background region, to control the number of independently encoded regions while preserving coverage of the entire image. Candidate priority scores for the first \(N\) rendered objects are computed by combining the normalized area \(a\) and the fill ratio \(f\) of the bounding-box as follows:
\begin{equation}
    \pi_k=\sqrt{a_k}\left((1-\lambda)+\lambda\sqrt{f_k}\right)
\end{equation}
where \(\pi\) is the candidate priority score, \(k\) is the \(k\)-th rendered object, and \(\lambda\) is a hyperparameter. We select the top-\(N\) grouping object by priority score as rendered subjects, with the remaining parts assigned to the background region. For the \(N\) rendered subjects, the square region information is constructed outward from the center of them with the image features of object and binary masks retaining in the region. The region information of the objects and the entire image are set into a frozen pretrained ViT-B/8 \cite{dosovitskiy2020image} together. The features of intermediate blocks of ViT-B/8 are extracted and averaged position-wise to obtain the subject features \(F_{\mathrm{obj}}^{\mathrm{Vit}}\) and the whole-image features \(F_{\mathrm{base}}^{\mathrm{Vit}}\), and \(F_{\mathrm{base}}^{\mathrm{Vit}}\) are converted into base view features \(F_{\text{base}}\) by adaptive pooling. For rendered subjects, after the corresponding spatial transformations, the binary masks of them are aligned with the spatial dimensions of \(F_{\mathrm{obj}}^{\mathrm{ViT}}\) via area interpolation after the corresponding spatial transformations, and the occupancy masks \(\mathrm{m}\) with values are yielded in the range \([0,1]\). Then \(\mathrm{m}\) is used to weight the features of the subjects region-wise, and an occupancy-normalized weighted average is adopted to obtain the object features of the rendered subjects \(F_{\mathrm{obj}}\) and the validity masks \(M_{\mathrm{obj}}\) as follows:
\begin{equation}
    F_{\mathrm{obj}}=\frac{\mathrm{AAP}\left(F^\mathrm{Vit}_\mathrm{obj} \odot \mathrm{m}\right)}{max{\left(\mathrm{AAP}{\left(\mathrm{m}\right)},\varepsilon\right)}},\quad M_{\mathrm{obj}}=\mathbf{1}\left[\mathrm{AAP}{\left(\mathrm{m}\right)}>0\right]
\end{equation}
where \(\mathrm{AAP}(\cdot)\) denotes adaptive average pooling and \(\varepsilon\) is a numerical stability constant. \(M_{\text{obj}}\) is used to indicate the parts of \(F_{\text{obj}}\) that contain the rendered subjects.

\subsection{Base View and Object-Level Quality Modeling}
After obtaining the base view features \(F_{\text{base}}\), the object features \(F_{\text{obj}}\) and the spatial validity masks \(M_{\text{obj}}\), we construct two complementary branches, a base view branch and an object branch. The base view branch extracts quality information from the spatial layout and overall appearance of the rendered image, and the object branch models the spatial relationships within each object first and then performs object interactions in conjunction with the global context, forming the representation and aggregation of object quality.

{\bf{Base View Quality Representation:}} In order to map the pre-trained visual features in the representation space used for quality assessment, we first apply a projection module \(P_{\mathrm{base}}(\cdot)\) to each base view token to reduce the channel dimension. The projection module sequentially consists of a linear mapping, GELU, LayerNorm (\(\operatorname{LN}\)), and Dropout. This operation only changes the number of feature channels without altering the number of spatial tokens or their corresponding positions. \(P_{\mathrm{base}}\left(F_{\mathrm{base}}\right)\) is set into a Swin Transformer Block \cite{liu2021swin} to refine the features. The module sequentially adopts window attention and shifted window attention to model spatial relationships within local windows and enables information exchange between different windows through window shifting. The resulting refined features are denoted as \(S_{base}\). Considering that different positions in the view image contribute unequally to quality prediction, we use a weight prediction head composed of \(\operatorname{LN}\) and a linear layer \(\operatorname{Linear_{dim\to 1}(\cdot)}\) to generate an aggregation logit for each refined token, and perform softmax normalization along the spatial positions to obtain the base view spatial aggregation weights \(w_{base}\), and construct the base view representation \(G_{\mathrm{base}}\):
\begin{equation}
\begin{aligned}
w_{\mathrm{base}}
&= \operatorname{softmax}_{\mathrm{sp}}\!\left(
    \operatorname{Linear}_{\mathrm{dim}\to 1}
    \bigl(\operatorname{LN}(S_{\mathrm{base}})\bigr)
    \right) \\
G_{\mathrm{base}}
&= \operatorname{LN}\!\left(
    w_{\mathrm{base}}^{\top} S_{\mathrm{base}}
    \right)
\end{aligned}
\end{equation}
where dim denotes the feature dimension. Finally, the base view branch score \(Q_{\mathrm{base}}\) for this view is obtained through a linear quality prediction head. The base view representation \(G_{\mathrm{base}}\) serve as context for subsequent inter-region interactions, and the base view score \(Q_{\mathrm{base}}\) is then adaptively fused with the object branch score and participates in training through the final scene prediction loss and the base view branch loss.

{\bf{Object Quality Representation:}} For the \(N\) subjects and one aggregated background region in the rendered view, we adopt a shared encoder to extract their quality representations separately. \(j=1,\dots,N\) denotes the rendered subjects, and \(j=0\) denotes the aggregated background. We first use a projection module \(P_{\mathrm{obj}}\), independent of the base view branch, to map each object token and add learnable grid position encodings. Meanwhile, a learnable CLS token is prepended to the sequence to construct the object sequence \(S_{\mathrm{obj}}\) and the validity sequence \(\tilde{M_{\mathrm{obj}}}\):
\begin{equation}
S_{\mathrm{obj}}=\left[\mathrm{CLS};P_{\mathrm{obj}}\left(F_{\mathrm{obj}}\right)+e\right], \quad\tilde{M_{\mathrm{obj}}}=\left[1;M_{\mathrm{obj}}\right]
\end{equation}
where \(e\) denotes the learnable embedding of the position and describes the relative position of a token within the region crop and does not represent identity of the object. Next, \(S_{\text{obj}}\) is fed into a spatial Transformer \cite{vaswani2017attention} for attention computation:
\begin{equation}
\operatorname{Attn}{\left( Q,K,V;\tilde{M_{\mathrm{obj}}}\right)}=\operatorname{softmax}{\left(\frac{Q K^T}{\sqrt{d}}+\mathcal{M}\right)} V
\end{equation}
where \(Q\), \(K\), and \(V\) are the queries, keys, and values obtained from the normalized \(S_{\text{obj}}\) through three different learned mappings, \(d\) is the dimension of a single attention head. The corresponding entry of the attention mask \(\mathcal{M}\) is set to \(0\) when the validity mask \(\tilde{M}_{\mathrm{obj},i}=1\), and to \(-\infty\) otherwise, masking out invalid positions. The validity mask prevents spatial tokens not covered by the current object from serving as the key-value set that can be attended to, thereby avoiding empty positions from participating in the attention aggregation of valid tokens while preserving a fixed sequence structure. All objects share the parameters of the spatial Transformer but are encoded separately. The output corresponding to the CLS token is taken as the representation of the appearance of the object \(C_{\text{obj}}\). To supplement the original position and relative size information of the object in the rendered image, we construct an object region descriptor \(\gamma_{\text{obj}}\) using 2D information such as the normalized bounding box, area ratio, center position, aspect ratio, and fill ratio, and concatenate it with \(C_{\text{obj}}\) followed by re-projection to obtain the object quality representation \(G_{\mathrm{obj}}\):
\begin{equation}
G_{\mathrm{obj}}=\overline{P_{\mathrm{obj}}}\left(\left[C_{\mathrm{ob j}};\gamma_{\mathrm{obj}}\right]\right)+\operatorname{Emb}{\left(\tau\right)}
\end{equation}
where \(\tau\) denotes the type of object, used to distinguish objects from the aggregated background. At this point, all \(N\) objects in the rendered image have obtained quality representations \(\{G_{\text{obj},j}\}_{j=1}^{N}\), and the aggregated background has also undergone the above processing and is stored in \(G_{\mathrm{obj},0}\).

\subsection{Object Interaction and Adaptive Fusion for View Quality}
We model interactions among object regions and between these regions and the representation of the base view within each rendered view \cite{ilse2018attention}, allowing local quality prediction to incorporate global context. To this end, we first jointly update the base view and object representations through an inter-region Transformer \cite{vaswani2017attention}. The second step is  to use the updated base view and object features after interaction to construct fused descriptors before separately generating the gating coefficients required for score fusion and the view representations required for subsequent scene aggregation. We introduce a learnable view-level aggregation token, \(\mathrm{CLS}_{\mathrm{view}}\), and concatenate it with the global representation \(G_{\mathrm{base}}\) and all object representations \(\{G_{\mathrm{obj},j}\}_{j=0}^{N}\) along the sequence dimension to form the  \(S_{\mathrm{view}}\). \(\text{CLS}_{\text{view}}\) is used to aggregate global and regional information throughout the view, unlike the CLS token only used for independent object encoding in the previous section. Then \(S_{\text{view}}\) is fed into the inter-object Transformer encoder to obtain the output \(C_{\text{view}}\) corresponding to \(\text{CLS}_{\text{view}}\), as well as the interacted base view representation and object representations \(G'_{\text{base}}\) and \(G'_{\text{obj},j}\). This process does not additionally introduce position embeddings defined by the object index, and the 2D position and scale information of objects has already been incorporated into the input representations through the object region descriptors. The interaction occurs only within the same rendered image and does not involve matching across different views. Two independently parameterized prediction heads, each implemented as a two-layer MLP with GELU activation and shared between regions, take the updated object representations $G'_{\mathrm{obj},j}$ as input to predict object quality scores $Q_{\mathrm{obj},j}$ and aggregation logits. The logits are normalized by softmax in valid regions to obtain the weights $w_{\mathrm{obj},j}$, which are used to aggregate both object quality scores and features:
\begin{equation}
Q_{\mathrm{obj}}=\sum\limits^N_{j=0}{w_{\mathrm{obj},j}} Q_{\mathrm{obj},j},\quad
\overline{G}_{\mathrm{obj}}=\sum\limits^N_{j=0}{w_{\mathrm{obj},j}} G'_{\mathrm{obj},j}
\end{equation}
\(Q_{\text{obj}}\) is the object branch quality prediction for the current view, and \(G_{\text{obj}}\) is the aggregated object feature. We concatenate \(C_{\text{view}}\), \(G'_{\text{base}}\), and \(G_{\text{obj}}\), which provide different sources of information, along the dimension of the feature to construct a fused descriptor, and map the fused descriptor to the view feature \(G_{\text{view}}\) used for subsequent cross-view aggregation:
\begin{equation}
\begin{split}
G_{\mathrm{view}} &= \operatorname{Dropout}\bigl(\operatorname{LN}\bigl(\operatorname{GELU}\bigl(W_{\mathrm{view}}\left[ C_{\mathrm{view}};G'_{\mathrm{base}};\overline{G}_{\mathrm{obj}}\right] \\
&\quad + b_{\mathrm{view}}\bigr)\bigr)\bigr)
\end{split}
\end{equation}
where \(W_{\mathrm{view}}\) and \(b_{\mathrm{view}}\) are the learnable weight matrix and bias vector of the projection layer, respectively. Considering that different views may rely differently on the complementary quality features provided by the base view branch and the object branch, we predict the fusion coefficients of the base view and object branches based on the fused descriptor:
\begin{equation}
\beta=\beta_{\text{min}}+\left(1-\beta_{\mathrm{min}}\right)\sigma\left(H_{\beta}\left(\left[C_{\mathrm{view}};G'_{\mathrm{base}};\overline{G}_{\mathrm{obj}}\right]\right)\right)
\end{equation}
where \(\sigma(\cdot)\) is the sigmoid function, \(H_{\beta}\) is the gating prediction network implemented as a two-layer MLP, and \(\beta_{\min}\) is the preset lower bound for the weight of the base view branch. The final quality score of the rendered image is the following:
\begin{equation}
Q_{\mathrm{view}}=\beta Q_{\mathrm{base}}+\left(1-\beta\right)Q_{\mathrm{obj}}
\end{equation}

\subsection{Distribution-Aware Scene Quality Aggregation}
The same NVS scene may exhibit different degrees of distortion under different viewpoints, and simply averaging view quality scores uniformly makes it difficult to reflect the differences in the contributions of different views to scene quality prediction. To this end, we combine adaptive aggregation based on view features with explicit quality distribution statistics, thereby providing overall quality level, inter-view discrepancy, and low-quality tail information for scene quality prediction while aggregating multi-view representations.
We use a weight prediction head \(H_{\mathrm{view}}\), shared across views, to generate a scalar logit for each view and apply softmax across valid views to obtain aggregation weights \(w_{\mathrm{view},i}\). The same weights are then used to aggregate the view features and quality scores into the scene representation \(G_{\mathrm{scene}}\) and the base quality score \(Q'_{\mathrm{scene}}\):
\begin{equation}
\begin{split}
G_{\mathrm{scene}} &=\sum\limits^V_{i=1}{w_{\mathrm{view},i} G_{\mathrm{view},i}},\quad
Q'_{\mathrm{scene}}=\sum\limits^V_{i=1}{w_{\mathrm{view},i}} Q_{\mathrm{view},i}
\end{split}
\end{equation}
Here, \(V\) denotes the number of rendered views in the NVS scene, and \(i\) denotes the \(i\)-th rendered view. Although \(Q'_{\text{scene}}\) serves as an attention-weighted score that can adaptively aggregate the predictions of each view, a single weighted average cannot fully describe the quality distribution of the view. For example, a set of views with relatively consistent quality and a set with pronounced quality variations may have the same average score, but they correspond to different viewing experiences in terms of the overall subjective perception of the scene. To this end, we introduce view quality distribution statistics to provide a basis for correcting the scene base score \(Q'_{\text{scene}}\). First, we compute the mean \(\mu_Q\) and population standard deviation \(\sigma_Q\) of view quality. Meanwhile, we take the minimum value in \(Q_{\text{view}}\) and the mean of the low-quality tail to construct a quality distribution statistics vector, and obtain the quality correction term through the correction prediction head \(H_{\text{scene}}\), ultimately yielding the quality of the NVS scene \(Q_{\text{scene}}\):
\begin{equation}
\begin{split}
Q_{\mathrm{scene}}&=Q'_{\mathrm{scene}}+H_{\mathrm{scene}}([G_{\mathrm{scene}};\mu_Q;\sigma_Q;Q_{\mathrm{min}};Q_{\mathrm{tail}};Q'_{\mathrm{scene}}])
\end{split}
\end{equation}
where \(Q_{\min}\) denotes the minimum value among the qualities of the view and \(Q_{\text{tail}}\) denotes the mean of the low-quality tail.

\subsection{Loss Function}
We train the model using only scene-level subjective quality labels. In addition to the final prediction \(Q_{\text{scene}}\), we also apply auxiliary supervision to the global and object branches, whose scene-level scores \(Q_{\text{scene}}^{\text{base}}\) and \(Q_{\text{scene}}^{\text{obj}}\) are obtained by uniformly averaging the branch predictions across views. We first adopt absolute quality regression to constrain the error between the predicted quality and the normalized subjective labels, and further emphasize the quality differences among different reconstructions of the same source scene through centered regression and correlation discrepancy:
\begin{equation}
\begin{cases}
\begin{split}
	\mathcal{L}_s&=\mathrm{Avg}(\mathrm{SL(} Q_{\mathrm{scene}}-\mathrm{GT)}+{\theta}_1·[\mathrm{SL(} Q^{\mathrm{base}}_{\mathrm{scene}}-\mathrm{GT)} \\
    &\quad +\mathrm{SL(} Q^{\mathrm{obj}}_{\mathrm{scene}}-\mathrm{GT)}+\mathrm{SL(} Q^e_{\mathrm{scene}}-\mathrm{GT^e)])}
\end{split}
    \\
	\mathcal{L}_c=\delta·[1-\operatorname{Corr}{\left( Q_{\text{scene}},\mathrm{GT}\right)]}
\end{cases}
\end{equation}
where \(\text{SL}(\cdot)\) denotes the Smooth L1 loss \cite{girshick2015fast}, GT denotes the scene-level quality label, \(Q^e_{\text{scene}}\) and \(\mathrm{GT}^e\) denote the differences between the predicted and GT scores and their own batch means, \(\theta\) denotes the weight vector, and \(\delta\) is a hyperparameter.
To reinforce the model's ability to distinguish quality differences among different reconstruction results of the same source scene, we further introduce a pairwise relative quality constraint \cite{burges2005learning}. Rendered views from the same source that satisfy \((m,n: m<n,\mathrm{GT_\textit{m}}-\mathrm{GT_\textit{n}}\geq\delta)\) are used to construct valid pairs, and a pairwise loss is introduced:
\begin{equation}
\begin{split}
\mathcal{L}_{\mathrm{mn}}&=\log\Bigl(1+\exp\bigl[-\operatorname{sign}{(\mathrm{GT_\textit{m}}-\mathrm{GT_\textit{n}})} \\
&\quad \left(Q_{\text{scene},m}-Q_{\text{scene},n}\right)\bigr]\Bigr)
\end{split}
\end{equation}
After obtaining \(\mathcal{L}_{mn}\), the valid pairwise losses are averaged and weighted according to the subjective score gap. Finally, the object-level pairwise loss \(\mathcal{L}_{\mathrm{mn}}^{\text{obj}}\) is further weighted to refine the image quality differences and obtain \(\mathcal{L}_{p}\):
\begin{equation}
\mathcal{L}_p=\theta_2·\left[\overline{\mathcal{L}_{\mathrm{mn}}}+\mathcal{L}^w_{\mathrm{mn}}+\mathcal{L}^{\mathrm{obj}}_{\mathrm{mn}}\right]
\end{equation}
The above pairs are all restricted to within the same source scene, and reconstructions from different scenes are not compared. When the set of valid pairs is empty, this loss is set to zero. In summary, the loss for NVS scene quality is expressed as:
\begin{equation}
\mathcal{L}=\mathcal{L}_s+\mathcal{L}_c+\mathcal{L}_p
\end{equation}

\begin{figure}[tbp]
    \centering
    \includegraphics[width=0.48\textwidth]{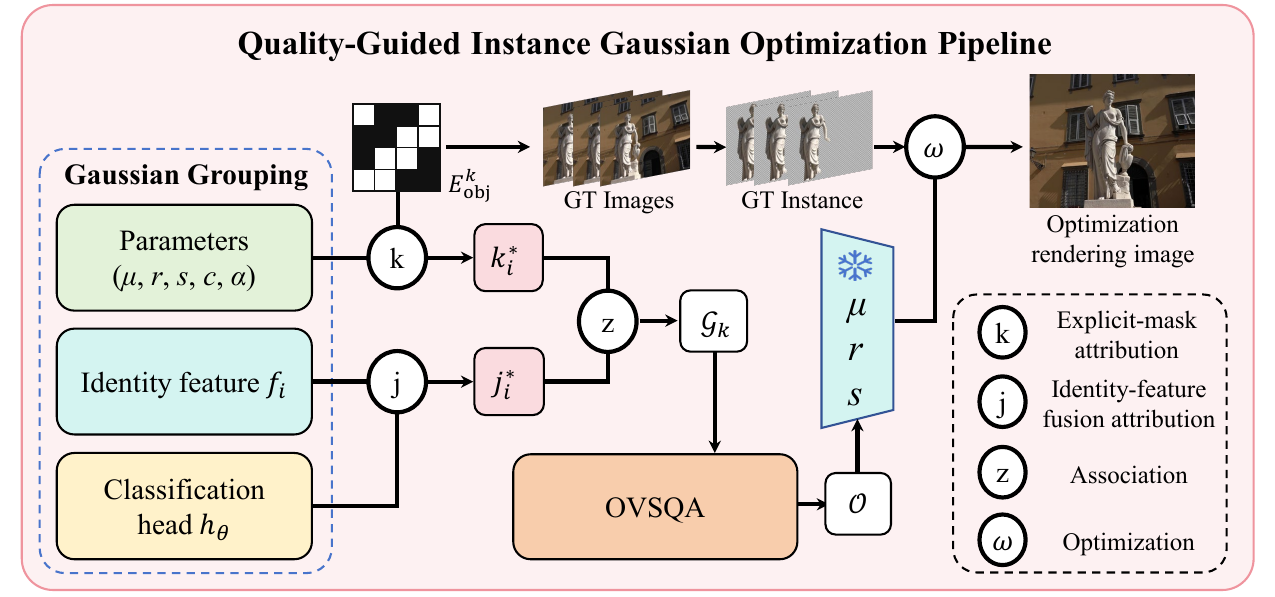}
    \caption{Quality-Guided Instance Gaussian Optimization. The parameters, identity feature and classification heads of Gaussian Grouping are the input of the optimization with the instance mask. Explicit-mask attribution and identity-feature fusion attribution jointly determine the set of instance Gaussians, which is further optimized under the supervision of GT instance. }
    \label{Fig_4_Opt}
\end{figure}

\subsection{Quality-Guided Instance Gaussian Optimization}
Based on our work on quality score prediction, we carry out a subsequent exploration in terms of selective optimization. The foundation of instance Gaussian optimization is instance grouping, and the prerequisite for scene instances to serve as optimization objects is that each instance remain consistent across the image sequence of the scene. Therefore, we use the SAM framework to select the first \(N\) instances and \(0\) the background in the designated frames as candidates. The 2D instance–3D Gaussian association part binds to the above requirements. The selective further optimization is carried out by the NR-guided instance selection and optimization. The entire process is shown in Fig. \ref{Fig_4_Opt}.

{\bf{2D instance–3D Gaussian association:}} Our association integrates two types of attribution methods, explicit-mask attribution and identity-feature fusion attribution. In explicit-mask attribution, we take the center coordinates \(c_i\) of Gaussian \(g_i\) as its initial input and project \(g_i\) to the pixel position in view \(v\) through the projection function \(\varphi_v\) determined by the camera parameters, and introduce an effective observation indicator \(a_{\mathrm{iv}}\in\{0,1\}\), only when the Gaussian center projection is valid, lies within the image, and passes the current occlusion approximation checking allows the \(a_{\mathrm{iv}}=1\). With the instance mask \(E^k_{\mathrm{obj}}(\cdot)\), obtained by the binary function \(1[\cdot]\), as:
\begin{equation}
\label{eqBI}
E^k_{\mathrm{obj}}(m)=1[L_v(m)=k]
\end{equation}
The \(g_i\) is assigned \(\mathrm{arg} \max\) to the highest-scoring foreground instance as follows:
\begin{equation}
\label{eq18}
k^*_i=\mathrm{arg} \max_{k \in \{1, \dots, N\}}\left(\sum_{v \in V_{\mathrm{train}}}a_{\mathrm{iv}}E_{\mathrm{obj}}^k \left(\varphi_v(c_i)\right)\right)  \\
\end{equation}

In identity-feature fusion attribution, with the 16-dimensional identity feature \(f_i\) of Gaussian Grouping as input, we use the Gaussian Grouping classification head \(h_{\theta}\) to compute the class probabilities and \(\mathrm{softmax}\) to obtain the highest. Since the classification obtained from \(h_\theta\) may not correspond to the classification in GT images, a mapping \(\phi\) is introduced to unify the two, as follows:
\begin{equation}
j^*_i= \phi\left[\mathrm{arg} \max_c \left(\mathrm{softmax}(h_{\theta}(f_i))\right)\right], f_i \in \mathbb{R}^{16}  \\
\end{equation}
where c is the number of classes. We integrate the above two types of attribution:

\begin{equation}
\tilde{z}_{i} =\begin{cases} k^*_i, n_{\mathrm{ik^*_i}} \geq n_{\mathrm{min}} \wedge r_{\mathrm{ik^*_i}} \geq \tau_{\mathrm{vote}} \\
j^*_i, \quad others
\end{cases}
\end{equation}
where \(n_{\mathrm{min}}\) and \(\tau_{\mathrm{vote}}\) are hyperparameters, set to 3 and 0.55, respectively. Among the foreground instances, the instance that gets the highest score and satisfies the support-score and ratio checks should be taken as the explicit-mask attribution. After a conservative geometric filtering \(b_i\), whose detailed description is in the supplementary material section VI. Appendix part A, the final \(N+1\) sets of 3D Gaussians partitioned by instance are obtained, expressed as:
\begin{equation}
z_i=\begin{cases} \begin{split} 0, &\quad \tilde{z}_{i}=0,\\
\tilde{z}_{i}, &\quad \tilde{z}_{i}>0 \wedge b_i=1, b_i \in {0,1}    \\
-1, &\quad \tilde{z}_{i}>0 \wedge b_i=0.\end{split}
\end{cases}
\end{equation}
\begin{equation}
\mathcal{G}_{k} = \{g_i \in \mathcal{G}|z_i=k\}
\end{equation}
where \(\mathcal{G}\) is the set of Gaussians, \(k=0,\ldots,N\) is the index of the background and foreground instances, and \(z_i=-1\) means Gaussians that fail the final attribution filtering and do not belong to any valid set of instances.

{\bf{NR-guided instance selection and optimization:}} The quality of Gaussian instances and the scene is predicted by our no-reference quality assessment process, and the instance NR score \( q_k\) and the scene NR score \(q_\mathrm{scene}\) are obtained, respectively. The strategy for selecting the set \(\mathcal{O}\) of instance Gaussians to be optimized is described as:
\begin{equation}
\mathcal{O}=\begin{cases} \begin{split} \mathcal{O}_\mathrm{low}, &\quad k>0 \wedge q_k<q_\mathrm{scene}\\
\mathcal{O}_\mathrm{high}, &\quad k>0 \wedge q_k>q_\mathrm{scene}\end{split}
\end{cases}
\end{equation}
The objective of the joint optimization can be summarized as:
\begin{equation}
\mathcal L_{\mathrm{ins}}= \frac{1}{|\mathcal O|} \sum_{k\in\mathcal O} \left[ \lambda_{\mathrm{rgb}}\mathcal L_{\mathrm{rgb}}^k +\lambda_{\mathrm{ssim}}\mathcal L_{\mathrm{ssim}}^k +\lambda_{\mathrm{id}}\mathcal L_{\mathrm{id}}^k \right] +\lambda_{\mathrm{out}}\mathcal L_{\mathrm{out}}
\end{equation}
where \(\mathcal L_{\mathrm{rgb}}^k\) is the RGB loss computed within the valid instance mask, \(\mathcal L_{\mathrm{ssim}}^k\) evaluates the local structure of the instance, and \(\mathcal L_{\mathrm{id}}^k\) maintains the correspondence between features and persistent instance IDs, and \(\mathcal L_{\mathrm{out}}\) is an out-of-region term used to constrain reconstruction changes in non-target regions. The weights in the current joint implementation are \(0.8, 0.2, 0.1, 0.05\), respectively, with equal-weight supervision applied across instances. \(\mathcal O\) is the set of instances selected for optimization and \(|\mathcal O|\) denotes its cardinality. 

Our Optimization supports two scheduling modes: a sequential mode evenly distributes the total optimization budget among the selected instances and optimization is performed instance by instance, and a joint mode carries out \(N\) rounds of optimization with a budgeted number of optimization steps and visible-region supervision per instance, followed with a joint update. The results presented in this paper are obtained in the joint mode and show the improvement effect of the PSNR metric of instances. Note that our current setting freezes the geometric parameters of instance Gaussians through gradient masking, restoration of frozen parameters, and handling of optimizer states, and updates only the appearance, opacity, and identity features of the selected Gaussians, ensuring that the Gaussian primitives will not drift again in space and thereby cause complex identity changes.

\section{Experiment}
\subsection{Dataset}
We evaluate OVSQA on five datasets with scene-level subjective quality annotations: Fieldwork \cite{liang2024perceptual}, Lab \cite{liang2024perceptual}, CBS \cite{hao2025mixed}, LLFF \cite{mildenhall2019local} and GSQA \cite{yang2024benchmark}. Each assessment sample corresponds to one reconstruction result, which contains rendered images of that result from multiple viewpoints and one scene-level quality label. Fieldwork, Lab, and LLFF each contain reconstructions of multiple scenes generated by 10 NVS methods, while CBS contains reconstructions of 6 scenes at 5 distortion levels. GSQA contains 120 rendered video sequences from 15 scenes. The subject scores across different datasets are uniformly oriented, so higher values indicate better quality. The experiments take the complete NVS scene as the assessment unit, rather than treating individual rendered images within it as independent labeled samples. The model predicts scene quality using only rendered images and their derived regions, without using reference images, camera poses, or native 3D representations, and without requiring object-level or view-level quality annotations.

\subsection{Settings}
{\bf{Dataset Split:}} We use K-fold cross-validation to train and test separately on each dataset, with K set to 9, 5, 3, 8 and 5 for Fieldwork \cite{liang2024perceptual}, Lab \cite{liang2024perceptual}, CBS \cite{hao2025mixed}, LLFF \cite{mildenhall2019local} and GSQA \cite{yang2024benchmark}, respectively. All splits are grouped by source scene, so that all reconstruction results and rendered views from the same group always remain in the same split. For Lab, the interpolation and extrapolation entries of the same source scene are merged, so the seven scene entries correspond to five source scene groups.

{\bf{Input and Network Configuration:}} The OVSQA training experiments use SAM2 \cite{ravi2025sam} to automatically generate grouping masks on the rendered images to be assessed, thus simulating the output of Gaussian Grouping \cite{GaussianGrouping}. When implemented in downstream tasks, no additional grouping mask generation is required. We set the number of subjects rendered to N = 7. The square crops for the rendered subjects include a 15\% context expansion, while the background region uses the full image as input. Both the full image and the region inputs are transformed into 224×224 RGB images and fed into a frozen pretrained ViT-B/8 \cite{dosovitskiy2020image}. We extract the normalized patch features from its 7–10th blocks and average them position-wise to obtain visual representations. The numerical stability constant is set to \(\varepsilon = 10^{-6}\). The projected feature dimension is uniformly set to \(d = 256\). The lower bound for the fusion for the global and object branches is set to \(\beta_{\min} = 0.30\). In scene aggregation, \(Q_{\text{tail}}\) is taken as the mean of the predicted scores of the lowest \(V/4\) valid views.

{\bf{Training Configuration:}} 64 uniformly sampled views are pre-cached to train for each reconstruction result, and different reconstruction results of the same source scene share the same sampled frame indices. The \(V = 32\) views are fixed and uniformly selected to evaluate. The model is trained with AdamW \cite{loshchilov2017decoupled} for 150 epochs, with a batch size of 8, an initial learning rate of \(3 \times 10^{-4}\), and a weight decay of \(10^{-4}\). The learning rate warm-up is applied for the first five epochs, followed by the cosine decay with a minimum learning rate of \(10^{-6}\). The gradient norm clipping threshold is set to 1.0 and mixed-precision training is enabled. Following the loss function in Section 3.E, the weight vectors are \(\theta_1 = (0.20, 0.10, 0.10)^T\), \(\theta_2 = (0.20, 0.10, 0.05)^T\), and these weights remain consistent across the five datasets.

{\bf{Evaluation Metrics:}} The Spearman rank correlation coefficient (SRCC), Pearson linear correlation coefficient (PLCC), and Kendall rank correlation coefficient (KRCC) are used to evaluate the consistency between the scene prediction score and the subjective label. For all three metrics, higher values indicate better performance.

\subsection{Comparison with Existing Quality Assessment Methods}
We compare OVSQA with representative baselines from five categories.
For image quality assessment (IQA), we evaluate FR methods such as PSNR \cite{wang2009mean}, SSIM \cite{wang2004image}, LPIPS \cite{zhang2018unreasonable}, and TOPIQ-FR \cite{chen2024topiq}, as well as NR methods such as MANIQA \cite{yang2022maniqa}, MUSIQ \cite{ke2021musiq}, CLIPIQA+ \cite{wang2023exploring}, and Q-Align \cite{wu2023q}.
For video quality assessment (VQA), we evaluate FR methods such as ST-GREED \cite{madhusudana2021st} and VMAF \cite{rassool2017vmaf}, as well as NR methods such as DOVER \cite{wu2023exploring}, FAST-VQA \cite{wu2022fast}, and SimpleVQA \cite{cheng2025simplevqa}.
We also evaluated SQA methods such as NOVA \cite{ghildyal2026non}, CrossScore \cite{wang2024crossscore}, and NVS-SQA \cite{qu2025nvs}.
Table~\ref{tabmain} presents the full comparison.

\begin{table*}[t]
\centering
\caption{Comparison with SQA, IQA, and VQA methods on five datasets.
The best and second-best results in each column are shown in
\textcolor{red}{red} and \textcolor{blue}{blue}, respectively.
``--'' denotes results not collected during experimental reproduction.}
\label{tabmain}
\begingroup
\setlength{\tabcolsep}{3pt}
\renewcommand{\arraystretch}{1.12}
\footnotesize
\resizebox{\textwidth}{!}{%
\begin{tabular}{@{}ll*{15}{c}@{}}
\toprule
\multirow{2}{*}{\textbf{Method}} &
\multirow{2}{*}{\textbf{QA Type}} &
\multicolumn{3}{c}{\textbf{Fieldwork} \textcolor{blue}{\cite{liang2024perceptual}}} &
\multicolumn{3}{c}{\textbf{Lab} \textcolor{blue}{\cite{liang2024perceptual}}} &
\multicolumn{3}{c}{\textbf{CBS} \textcolor{blue}{\cite{hao2025mixed}}} &
\multicolumn{3}{c}{\textbf{LLFF} \textcolor{blue}{\cite{mildenhall2019local}}} &
\multicolumn{3}{c}{\textbf{GSQA} \textcolor{blue}{\cite{yang2024benchmark}}} \\
\cmidrule(lr){3-5}\cmidrule(lr){6-8}\cmidrule(lr){9-11}
\cmidrule(lr){12-14}\cmidrule(lr){15-17}
& & SRCC & PLCC & KRCC
  & SRCC & PLCC & KRCC
  & SRCC & PLCC & KRCC
  & SRCC & PLCC & KRCC
  & SRCC & PLCC & KRCC \\
\midrule
PSNR \textcolor{blue}{\cite{wang2009mean}} & \multirow{7}{*}{FR-IQA} &
    0.531 & 0.617 & 0.437 &
    -0.174 & 0.061 & -0.116 &
    0.764 & 0.789 & 0.617 &
    -- & -- & -- &
    0.798 & 0.814 & 0.659 \\
SSIM \textcolor{blue}{\cite{wang2004image}} &  &
    0.393 & 0.471 & 0.319 &
    -0.211 & 0.059 & -0.176 &
    0.568 & 0.617 & 0.455 &
    -- & -- & -- &
    0.829 & 0.719 & 0.689 \\
MS-SSIM \textcolor{blue}{\cite{wang2003multiscale}} &  &
    0.778 & 0.738 & 0.635 &
    0.117 & 0.228 & 0.057 &
    0.916 & 0.883 & 0.769 &
    -- & -- & -- &
    0.843 & 0.701 & 0.698 \\
LPIPS \textcolor{blue}{\cite{zhang2018unreasonable}} &  &
    0.740 & 0.730 & 0.615 &
    0.402 & 0.398 & 0.305 &
    0.899 & 0.906 & 0.741 &
    -- & -- & -- &
    0.791 & 0.666 & 0.641 \\
DISTS \textcolor{blue}{\cite{ding2020image}} &  &
    0.735 & 0.773 & 0.640 &
    0.636 & 0.517 & 0.467 &
    0.929 & 0.920 & 0.778 &
    -- & -- & -- &
    0.860 & 0.826 & 0.733 \\
ST-LPIPS \textcolor{blue}{\cite{ghildyal2022shift}} &  &
    0.766 & 0.767 & 0.669 &
    0.675 & 0.628 & 0.526 &
    0.875 & 0.873 & 0.714 &
    -- & -- & -- &
    0.816 & 0.720 & 0.672 \\
TOPIQ-FR \textcolor{blue}{\cite{chen2024topiq}} &  &
    0.838 & 0.841 & \textcolor{blue}{\textbf{0.728}} &
    \textcolor{blue}{\textbf{0.765}} & \textcolor{blue}{\textbf{0.659}} & \textcolor{red}{\textbf{0.623}} &
    0.942 & 0.854 & 0.801 &
    -- & -- & -- &
    0.760 & 0.758 & 0.621 \\
\midrule
BRISQUE \textcolor{blue}{\cite{mittal2012no}} & \multirow{11}{*}{NR-IQA} &
    0.204 & 0.185 & 0.185 &
    0.491 & 0.418 & 0.362 &
    0.847 & 0.850 & 0.681 &
    -0.086 & -0.090 & -0.089 &
    -0.239 & -0.154 & -0.161 \\
MANIQA \textcolor{blue}{\cite{yang2022maniqa}} &  &
    0.723 & 0.750 & 0.610 &
    0.403 & 0.335 & 0.305 &
    0.866 & 0.867 & 0.704 &
    0.059 & -0.036 & 0.039 &
    0.657 & 0.621 & 0.527 \\
MUSIQ \textcolor{blue}{\cite{ke2021musiq}} &  &
    0.692 & 0.736 & 0.570 &
    0.559 & 0.446 & 0.418 &
    0.939 & 0.934 & 0.797 &
    0.012 & 0.081 & 0.011 &
    0.661 & 0.534 & 0.509 \\
TOPIQ-NR \textcolor{blue}{\cite{chen2024topiq}} &  &
    0.751 & 0.766 & 0.635 &
    0.565 & 0.512 & 0.407 &
    0.928 & 0.904 & 0.769 &
    -0.006 & -0.022 & -0.028 &
    0.702 & 0.644 & 0.556 \\
ARNIQA \textcolor{blue}{\cite{agnolucci2024arniqa}} &  &
    0.679 & 0.701 & 0.570 &
    0.504 & 0.426 & 0.400 &
    0.896 & 0.884 & 0.737 &
    0.073 & -0.033 & 0.039 &
    0.687 & 0.627 & 0.522 \\
CLIPIQA \textcolor{blue}{\cite{wang2023exploring}} &  &
    0.522 & 0.548 & 0.422 &
    0.482 & 0.467 & 0.356 &
    0.821 & 0.839 & 0.654 &
    0.020 & 0.037 & -0.006 &
    0.601 & 0.580 & 0.458 \\
CLIPIQA+ \textcolor{blue}{\cite{wang2023exploring}} &  &
    0.749 & 0.780 & 0.644 &
    0.603 & 0.436 & 0.449 &
    \textcolor{blue}{\textbf{0.958}} & \textcolor{blue}{\textbf{0.942}} & \textcolor{blue}{\textbf{0.825}} &
    -0.076 & 0.012 & -0.061 &
    0.652 & 0.590 & 0.503 \\
Q-Align \textcolor{blue}{\cite{wu2023q}} &  &
    0.820 & 0.846 & 0.709 &
    0.532 & 0.520 & 0.411 &
    0.912 & 0.917 & 0.764 &
    0.100 & 0.168 & 0.072 &
    0.839 & 0.839 & 0.674 \\
NIQE \textcolor{blue}{\cite{mittal2012making}} &  &
    0.335 & 0.304 & 0.254 &
    0.631 & 0.486 & 0.471 &
    0.746 & 0.777 & 0.584 &
    -0.086 & -0.107 & -0.072 &
    -0.247 & -0.165 & -0.176 \\
HyperIQA \textcolor{blue}{\cite{su2020blindly}} &  &
    0.612 & 0.638 & 0.501 &
    0.431 & 0.368 & 0.308 &
    0.816 & 0.816 & 0.603 &
    -0.094 & -0.093 & -0.083 &
    0.697 & 0.627 & 0.537 \\
LIQE \textcolor{blue}{\cite{zhang2023blind}} &  &
    0.733 & 0.759 & 0.615 &
    0.520 & 0.450 & 0.363 &
    0.859 & 0.920 & 0.700 &
    0.096 & 0.112 & 0.072 &
    0.704 & 0.680 & 0.544 \\
\midrule
ST-GREED \textcolor{blue}{\cite{madhusudana2021st}} & \multirow{4}{*}{FR-VQA} &
    0.821 & 0.810 & 0.653 &
    0.642 & 0.556 & 0.455 &
    -- & -- & -- &
    -- & -- & -- &
    0.787 & 0.676 & 0.627 \\
VMAF \textcolor{blue}{\cite{rassool2017vmaf}} &  &
    0.813 & 0.826 & 0.643 &
    0.637 & 0.376 & 0.454 &
    -- & -- & -- &
    -- & -- & -- &
    \textcolor{blue}{\textbf{0.867}} & \textcolor{red}{\textbf{0.876}} & \textcolor{blue}{\textbf{0.738}} \\
ColorVideoVDP \textcolor{blue}{\cite{mantiuk2024colorvideovdp}} &  &
    0.803 & 0.850 & 0.636 &
    0.608 & 0.491 & 0.434 &
    -- & -- & -- &
    -- & -- & -- &
    0.855 & 0.820 & 0.730 \\
CGVQM-2 \textcolor{blue}{\cite{jindal2025cgvqm+}} &  &
    0.788 & 0.836 & 0.617 &
    0.626 & 0.412 & 0.434 &
    -- & -- & -- &
    -- & -- & -- &
    0.812 & 0.704 & 0.666 \\
\midrule
DOVER \textcolor{blue}{\cite{wu2023exploring}} & \multirow{4}{*}{NR-VQA} &
    0.725 & 0.842 & 0.543 &
    -0.089 & -0.120 & -0.057 &
    -- & -- & -- &
    -0.040 & -0.012 & -0.023 &
    0.357 & 0.333 & 0.286 \\
FAST-VQA \textcolor{blue}{\cite{wu2022fast}} &  &
    0.616 & 0.749 & 0.451 &
    -0.415 & -0.346 & -0.236 &
    -- & -- & -- &
    -0.078 & -0.108 & -0.058 &
    0.209 & 0.270 & 0.136 \\
SimpleVQA \textcolor{blue}{\cite{cheng2025simplevqa}} &  &
    0.542 & 0.636 & 0.371 &
    -0.199 & -0.197 & -0.114 &
    -- & -- & -- &
    0.278 & 0.238 & 0.176 &
    0.460 & 0.413 & 0.357 \\
FasterVQA \textcolor{blue}{\cite{wu2023neighbourhood}} &  &
    0.321 & 0.550 & 0.220 &
    -0.215 & -0.216 & -0.135 &
    -- & -- & -- &
    -0.083 & -0.089 & -0.058 &
    0.217 & 0.230 & 0.158 \\
\midrule
NOVA \textcolor{blue}{\cite{ghildyal2026non}} & \multirow{3}{*}{SQA} &
    \textcolor{blue}{\textbf{0.887}} & \textcolor{blue}{\textbf{0.876}} & 0.706 &
    0.323 & 0.387 & 0.236 &
    0.931 & 0.936 & 0.801 &
    -- & -- & -- &
    0.738 & 0.745 & 0.601 \\
CrossScore \textcolor{blue}{\cite{wang2024crossscore}} &  &
    0.203 & 0.271 & 0.151 &
    -0.124 & -0.086 & -0.091 &
    0.770 & 0.782 & 0.603 &
    -- & -- & -- &
    0.208 & 0.173 & 0.144 \\
NVS-SQA \textcolor{blue}{\cite{qu2025nvs}} &  &
    0.822 & 0.814 & 0.699 &
    0.560 & 0.607 & 0.433 &
    0.337 & 0.424 & 0.378 &
    \textcolor{blue}{\textbf{0.688}} & \textcolor{blue}{\textbf{0.646}} & \textcolor{blue}{\textbf{0.600}} &
    0.499 & 0.446 & 0.385 \\
\midrule
OVSQA & NR-SQA &
    \textcolor{red}{\textbf{0.912}} & \textcolor{red}{\textbf{0.915}} & \textcolor{red}{\textbf{0.844}} &
    \textcolor{red}{\textbf{0.772}} & \textcolor{red}{\textbf{0.674}} & \textcolor{blue}{\textbf{0.600}} &
    \textcolor{red}{\textbf{0.964}} & \textcolor{red}{\textbf{0.963}} & \textcolor{red}{\textbf{0.896}} &
    \textcolor{red}{\textbf{0.794}} & \textcolor{red}{\textbf{0.768}} & \textcolor{red}{\textbf{0.656}} &
    \textcolor{red}{\textbf{0.869}} & \textcolor{blue}{\textbf{0.856}} & \textcolor{red}{\textbf{0.755}} \\
\bottomrule
\end{tabular}%
}
\endgroup
\end{table*}

Compared with existing SQA methods, OVSQA shows improved agreement with subjective rankings on Fieldwork and LLFF. On Fieldwork, OVSQA improves SRCC over NOVA from 0.887 to 0.912 and increases KRCC by 0.138, indicating better agreement in the pairwise ordering of reconstructions. On LLFF, OVSQA raises SRCC from 0.688 for NVS-SQA to 0.794. The gains on both datasets extend to comparisons with methods specifically designed to assess NVS scenes.

The general-purpose NR baselines show greater variation across datasets. For example, CLIPIQA+ achieves a high SRCC of 0.958 on CBS, but its SRCC drops to -0.076 on LLFF. The NR-VQA baselines also show limited agreement with subjective scores on LLFF, where SimpleVQA achieves the highest SRCC in this group at 0.278. OVSQA achieves the highest SRCC on both CBS and LLFF. These results suggest that quality cues captured by general-purpose IQA and VQA models are informative on some NVS datasets, with their effectiveness varying across datasets.

OVSQA also achieves competitive results against FR baselines without using reference inputs. On Fieldwork, OVSQA achieves an SRCC of 0.912. On GSQA, OVSQA achieves a KRCC of 0.755. These results indicate that effective SQA requires more than reference-based fidelity measurement: it also requires modeling how degradation is distributed across objects and views. OVSQA supports the value of organizing quality evidence across multiple levels, particularly when reference images are unavailable.

Overall, OVSQA ranks first in 13 of the 15 dataset–metric combinations in Table~\ref{tabmain}. It achieves the highest SRCC on all five datasets and the highest PLCC on four, showing consistent agreement with subjective rankings as well as strong linear correlation with subjective scores. This pattern is consistent with the design of OVSQA, which combines local object-level cues with whole-view context and aggregates quality evidence across views to estimate scene quality.

\begin{figure*}[htbp]
    \centering
    \includegraphics[width=1\textwidth]{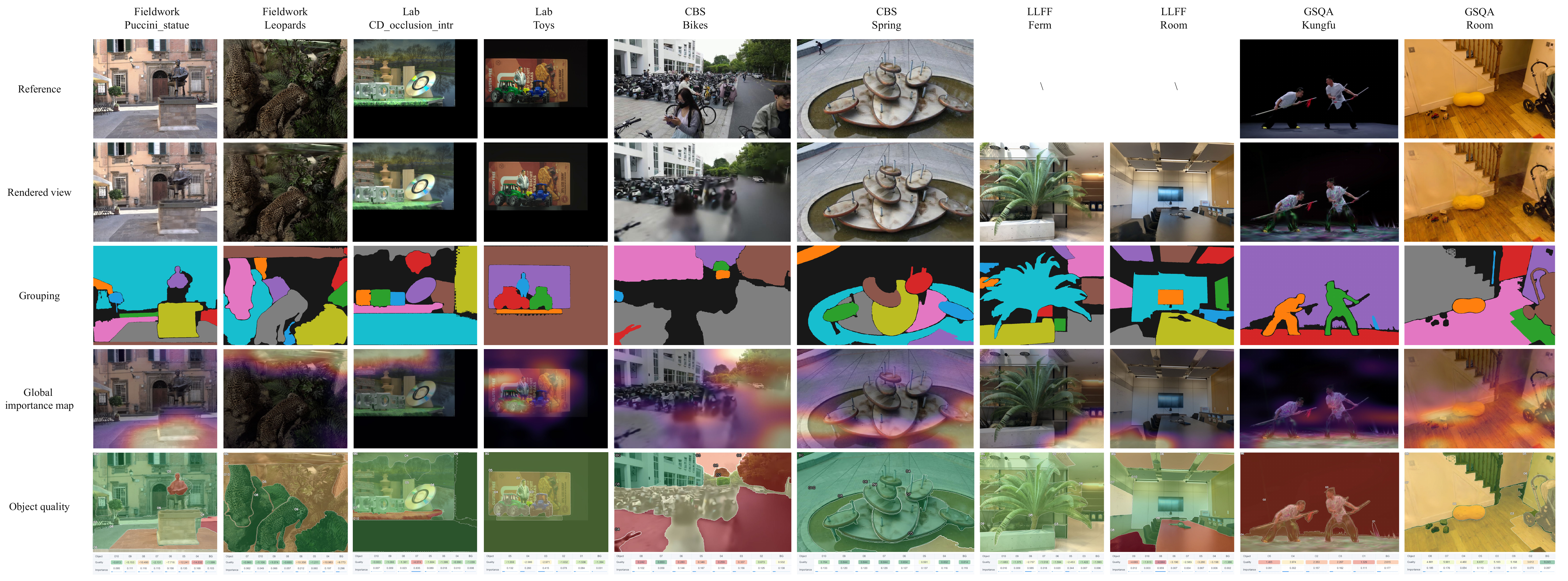}
    \caption{Qualitative visualization of object-level quality predictions. Each column shows a scene’s reference image (where available), rendered view, grouping, global importance map, and object quality predictions. With only scene-level supervision, the model reveals local quality variations.}
    \label{Fig_5_Qua}
\end{figure*}

\subsection{Qualitative experiment}
OVSQA uses hierarchical modeling across object, view, and scene levels to predict overall scene quality while generating object quality scores that incorporate global context and view quality scores that fuse base view and object information. We conduct a qualitative analysis from two aspects, object quality prediction and view-weighted aggregation, to examine the OVSQA's perceptual behavior regarding quality variations at the spatial and viewpoint levels.

\begin{figure}[tbp]
    \centering
    \includegraphics[width=\linewidth]{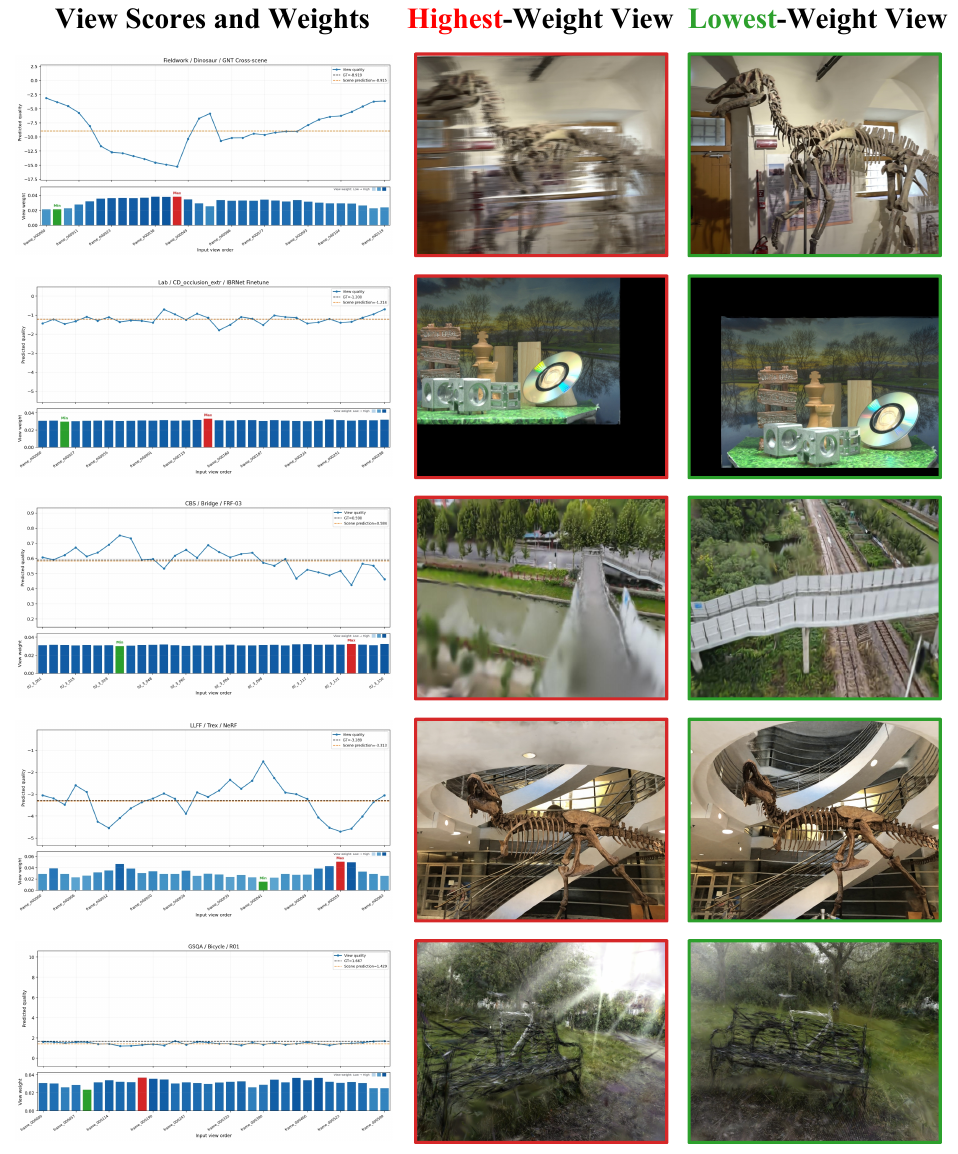}
    \caption{Qualitative visualization of view quality scores and aggregation weights. Each example shows view scores and weights alongside the highest-weight (red) and
    lowest-weight (green) views. Several examples illustrate higher weights assigned to visibly degraded views, emphasizing their contribution to scene quality prediction.}
    \label{Fig_6_exp}
\end{figure}

To intuitively demonstrate the OVSQA's quality perception capability at the object level, we select 10 representative scenes from 5 datasets and show their rendered views, region groupings, global importance maps, and object quality predictions. As shown in Fig. \ref{Fig_5_Qua}, although training uses only scene-level subjective quality labels, OVSQA is still able to produce independent quality predictions for different objects and background regions, thereby revealing local quality differences that a single scene score cannot capture. Combined with the rendered images, it can be observed that lower object scores correspond to some of the more noticeable local degradations. For example, in the Bikes scene from CBS, noticeably blurred local regions receive lower quality predictions, while regions with relatively clear structure are scored higher; in the Room scene from LLFF, the foreground furniture and adjacent areas also exhibit quality distinct from other regions. This object-level quality feedback further equips the scene quality assessment with the ability to localize weak regions, providing a basis for selecting optimization targets in subsequent reconstruction. By prioritizing low-quality objects, the limited optimization budget can be allocated to regions that most need improvement, thereby enhancing the targeting and efficiency of reconstruction optimization.

To analyze OVSQA's aggregation behavior with respect to quality information from different viewpoints, Fig. \ref{Fig_6_exp} shows the view quality scores, aggregation weights, and the rendered views with the highest and lowest weights for 5 selected cases across 5 datasets. In multiple scenes, the model tends to assign higher aggregation weights to lower-quality views. For example, in the Dinosaur scene from Fieldwork, the highest-weight views exhibit noticeable blur, ghosting, or structural degradation, while the lowest-weight views have relatively intact subject contours and details; the Trex scene from LLFF also shows a corresponding relationship in which low-scoring views receive higher weights. This indicates that OVSQA can focus on views that are more likely to expose reconstruction defects, allowing the degradation information that carry to be fully reflected in SQA. In other words, adaptive aggregation attends to information from weak views: when severe distortion appears only at a few camera poses, increasing the contribution of these views helps mitigate the information dilution caused by uniform averaging and reduces the risk of a large number of clearer views masking local quality degradation, thereby enabling scene-level quality assessment to more fully reflect the quality degradation that may be encountered during novel view browsing.

\subsection{Ablation Study}
To assess the contribution of each component to SQA, we conduct ablation studies on Fieldwork, Lab, and LLFF from five aspects: (1) branch complementarity and view score fusion; (2) object aggregation and base view spatial aggregation; (3) adaptive branch fusion and cross-view aggregation; (4) distribution-aware scene residual correction; and (5) the number of selected object regions.

\begin{table}[t]
    \centering
    \caption{Ablation study of the base view and object branches and view score fusion.
    The best results for each dataset are highlighted in \textcolor{red}{\textbf{red}}.}
    \label{tab2}
    \begingroup
    \fontsize{8}{10}\selectfont
    \setlength{\tabcolsep}{2.5pt}
    \renewcommand{\arraystretch}{1.10}
    \begin{tabular*}{\columnwidth}{@{\extracolsep{\fill}}clccc@{}}
        \toprule[1.0pt]
        \textbf{Dataset} & \textbf{Model} & \textbf{SRCC} & \textbf{PLCC} & \textbf{KRCC} \\
        \midrule[0.4pt]
        \multirow{5}{*}{Fieldwork}
        & Base View Branch Only & 0.904 & 0.897 & 0.834 \\
        & Object Branch Only & 0.875 & 0.871 & 0.819 \\
        & $Q_{\mathrm{view}} = Q_{\mathrm{base}}$ & 0.908 & 0.904 & 0.822 \\
        & $Q_{\mathrm{view}} = Q_{\mathrm{obj}}$ & 0.894 & 0.874 & 0.824 \\
        & Full Model & \textcolor{red}{\textbf{0.912}} & \textcolor{red}{\textbf{0.915}} & \textcolor{red}{\textbf{0.844}} \\
        \midrule[0.35pt]
        \multirow{5}{*}{Lab}
        & Base View Branch Only & 0.637 & 0.636 & 0.482 \\
        & Object Branch Only & 0.711 & 0.670 & 0.565 \\
        & $Q_{\mathrm{view}} = Q_{\mathrm{base}}$ & 0.697 & 0.467 & 0.511 \\
        & $Q_{\mathrm{view}} = Q_{\mathrm{obj}}$ & 0.757 & 0.664 & 0.596 \\
        & Full Model & \textcolor{red}{\textbf{0.772}} & \textcolor{red}{\textbf{0.674}} & \textcolor{red}{\textbf{0.600}} \\
        \midrule[0.35pt]
        \multirow{5}{*}{LLFF}
        & Base View Branch Only & 0.714 & 0.710 & 0.528 \\
        & Object Branch Only & 0.658 & 0.635 & 0.489 \\
        & $Q_{\mathrm{view}} = Q_{\mathrm{base}}$ & 0.636 & 0.750 & 0.511 \\
        & $Q_{\mathrm{view}} = Q_{\mathrm{obj}}$ & 0.747 & 0.711 & 0.594 \\
        & Full Model & \textcolor{red}{\textbf{0.794}} & \textcolor{red}{\textbf{0.768}} & \textcolor{red}{\textbf{0.656}} \\
        \bottomrule[1.0pt]
    \end{tabular*}
    \endgroup
\end{table}

\begin{table}[t]
    \centering
    \caption{Ablation study of object aggregation and base view spatial aggregation. The best results are highlighted in \textcolor{red}{\textbf{red}}.}
    \label{tab3}
    \begingroup
    \fontsize{8}{10}\selectfont
    \setlength{\tabcolsep}{2.5pt}
    \renewcommand{\arraystretch}{1.10}
    \begin{tabular*}{\columnwidth}{@{\extracolsep{\fill}}clccc@{}}
        \toprule[1.0pt]
        \textbf{Dataset} & \textbf{Model} & \textbf{SRCC} & \textbf{PLCC} & \textbf{KRCC} \\
        \midrule[0.4pt]
        \multirow{3}{*}{Fieldwork}
        & Uniform Object Aggregation & 0.676 & 0.689 & 0.487 \\
        & Uniform Base View Spatial Aggregation & 0.775 & 0.765 & 0.587 \\
        & Full Model & \textcolor{red}{\textbf{0.912}} & \textcolor{red}{\textbf{0.915}} & \textcolor{red}{\textbf{0.844}} \\
        \midrule[0.35pt]
        \multirow{3}{*}{Lab}
        & Uniform Object Aggregation & 0.377 & 0.403 & 0.271 \\
        & Uniform Base View Spatial Aggregation & 0.680 & 0.469 & 0.521 \\
        & Full Model & \textcolor{red}{\textbf{0.772}} & \textcolor{red}{\textbf{0.674}} & \textcolor{red}{\textbf{0.600}} \\
        \midrule[0.35pt]
        \multirow{3}{*}{LLFF}
        & Uniform Object Aggregation & 0.639 & 0.612 & 0.468 \\
        & Uniform Base View Spatial Aggregation & 0.727 & 0.728 & 0.572 \\
        & Full Model & \textcolor{red}{\textbf{0.794}} & \textcolor{red}{\textbf{0.768}} & \textcolor{red}{\textbf{0.656}} \\
        \bottomrule[1.0pt]
    \end{tabular*}
    \endgroup
\end{table}

{\bf{Branch complementarity and view score fusion:}} We examine branch complementarity and view score fusion in Table~\ref{tab2}. The base view and object branch variants each retain one feature branch and remove the auxiliary supervision associated with the other. In the score fusion variants, both feature branches remain active, and the view quality score \(Q_{\mathrm{view}}\) is set to either \(Q_{\mathrm{base}}\) or \(Q_{\mathrm{obj}}\).

The base view branch yields higher SRCC on Fieldwork and LLFF, while the object branch yields higher SRCC on Lab. Even on Lab, where the object branch performs better, the full model improves SRCC over it by 0.061. This suggests that overall layout and appearance cues complement the regional quality cues captured by the object branch. The score ablations reveal a different trade-off when both feature branches are retained. On LLFF, using \(Q_{\mathrm{obj}}\) as the view score yields higher SRCC, while using \(Q_{\mathrm{base}}\) yields higher PLCC. Adaptive fusion improves SRCC by 0.047 over the better of these two variants on LLFF. The full model achieves the highest correlations across all three datasets, supporting both the use of complementary representations and the adaptive fusion of their quality scores.

\begin{table}[t]
    \centering
    \caption{Ablation study of branch fusion and view aggregation. The best results are highlighted in \textcolor{red}{\textbf{red}}.}
    \label{tab4}
    \begingroup
    \fontsize{8}{10}\selectfont
    \setlength{\tabcolsep}{2.5pt}
    \renewcommand{\arraystretch}{1.10}
    \begin{tabular*}{\columnwidth}{@{\extracolsep{\fill}}clccc@{}}
        \toprule[1.0pt]
        \textbf{Dataset} & \textbf{Model} & \textbf{SRCC} & \textbf{PLCC} & \textbf{KRCC} \\
        \midrule[0.4pt]
        \multirow{3}{*}{Fieldwork}
        & Uniform Branch Fusion & 0.702 & 0.705 & 0.516 \\
        & Uniform View Aggregation & 0.670 & 0.728 & 0.509 \\
        & Full Model & \textcolor{red}{\textbf{0.912}} & \textcolor{red}{\textbf{0.915}} & \textcolor{red}{\textbf{0.844}} \\
        \midrule[0.35pt]
        \multirow{3}{*}{Lab}
        & Uniform Branch Fusion & 0.711 & 0.525 & 0.511 \\
        & Uniform View Aggregation & 0.672 & 0.588 & 0.483 \\
        & Full Model & \textcolor{red}{\textbf{0.772}} & \textcolor{red}{\textbf{0.674}} & \textcolor{red}{\textbf{0.600}} \\
        \midrule[0.35pt]
        \multirow{3}{*}{LLFF}
        & Uniform Branch Fusion & 0.771 & 0.719 & 0.617 \\
        & Uniform View Aggregation & 0.792 & 0.754 & 0.633 \\
        & Full Model & \textcolor{red}{\textbf{0.794}} & \textcolor{red}{\textbf{0.768}} & \textcolor{red}{\textbf{0.656}} \\
        \bottomrule[1.0pt]
    \end{tabular*}
    \endgroup
\end{table}


\textbf{Spatially weighted aggregation.}
We evaluate learned spatial weighting in the two branches separately. The uniform object aggregation variant replaces the learned weights $w_{\text{obj}}$ with equal weights across valid object and background regions. The uniform base view spatial aggregation variant replaces $w_{\text{base}}$ with equal weights when pooling spatial tokens, while retaining the Transformer's self-attention.

As shown in Table~\ref{tab3}, uniform object aggregation reduces SRCC by 0.236, 0.395, and 0.155 on Fieldwork, Lab, and LLFF, respectively, compared with the full model. This suggests that equal weighting can dilute informative quality cues even after object features have been extracted. Uniform base view spatial aggregation reduces SRCC by 0.137, 0.092, and 0.067 on the same datasets, with PLCC and KRCC also decreasing. These results suggest that the two branches benefit from weighting spatial evidence at different levels. The object branch can emphasize regions that carry informative quality cues, while the base view branch can emphasize relevant spatial tokens within the full view.

\textbf{Adaptive branch fusion and cross-view aggregation:}
We examine the two aggregation stages by replacing learned weights with uniform weights at one stage at a time. For branch fusion, we fix $\beta = 0.5$, giving the base view and object branches equal weight in each view's quality score. For cross-view aggregation, we replace the learned weights $w_{\text{view}}$ with equal weights across all valid views.

As shown in Table~\ref{tab4}, adaptive branch fusion improves all three metrics over uniform fusion on both Fieldwork and Lab, with SRCC gains of 0.210 and 0.061, respectively. Together with the single-branch ablations, these results suggest that the relative importance of global appearance and local object cues can vary across views, favoring adaptive weighting of the two branches. At the scene level, the full model also outperforms the variant with uniform view aggregation. When degradation is visible in only a few views, averaging their scores with those of many clearer views can dilute their influence on the scene score. Learning view weights helps preserve the quality cues provided by these degraded views.

\begin{table}[t]
    \centering
    \caption{Ablation study of scene residual correction. The best results are highlighted in \textcolor{red}{\textbf{red}}. Here, w/o denotes without.}
    \label{tab5}
    \begingroup
    \fontsize{8}{10}\selectfont
    \setlength{\tabcolsep}{2.5pt}
    \renewcommand{\arraystretch}{1.10}
    \begin{tabular*}{\columnwidth}{@{\extracolsep{\fill}}clccc@{}}
        \toprule[1.0pt]
        \textbf{Dataset} & \textbf{Model} & \textbf{SRCC} & \textbf{PLCC} & \textbf{KRCC} \\
        \midrule[0.4pt]
        \multirow{2}{*}{Fieldwork}
        & w/o Scene Residual & 0.894 & 0.889 & \textcolor{red}{\textbf{0.849}} \\
        & Full Model & \textcolor{red}{\textbf{0.912}} & \textcolor{red}{\textbf{0.915}} & 0.844 \\
        \midrule[0.35pt]
        \multirow{2}{*}{Lab}
        & w/o Scene Residual & 0.741 & \textcolor{red}{\textbf{0.690}} & 0.567 \\
        & Full Model & \textcolor{red}{\textbf{0.772}} & 0.674 & \textcolor{red}{\textbf{0.600}} \\
        \midrule[0.35pt]
        \multirow{2}{*}{LLFF}
        & w/o Scene Residual & 0.736 & 0.728 & 0.572 \\
        & Full Model & \textcolor{red}{\textbf{0.794}} & \textcolor{red}{\textbf{0.768}} & \textcolor{red}{\textbf{0.656}} \\
        \bottomrule[1.0pt]
    \end{tabular*}
    \endgroup
\end{table}

{\bf{Distribution-aware scene residual correction:}} Finally, we examine the role of scene residual correction. After removing this module, directly using the weighted view score \(Q'_{\text{scene}}\) as the final quality prediction of scene. By contrast, the full model uses distribution statistics that is combined scene features with view scores to correct the base prediction.

The ablation results are shown in Table \ref{tab5}. This indicates that on this dataset, correction combining scene representations with score distribution information can complement the single weighted-average prediction and improve the consistency between scene quality prediction and subjective assessment. However, residual correction does not yield gains on all metrics, and we believe this is related to the different datasets' varying needs for information beyond base aggregation. When the weighted view scores are not yet sufficient to describe subjective scene quality, distribution statistics can provide additional evidence, and residual correction therefore has greater room for improvement; when base aggregation already reflects certain quality relationships relatively well, the gains from additional correction may be limited. Overall, this module improves seven of the nine metrics, providing an effective complement to scene score prediction, but its gains are dataset- and metric-dependent.

\begin{table}[t]
    \centering
    \caption{Ablation study of the number of rendered subjects. The best results are highlighted in \textcolor{red}{\textbf{red}}.}
    \label{tab6}
    \begingroup
    \fontsize{8}{10}\selectfont
    \setlength{\tabcolsep}{2.5pt}
    \renewcommand{\arraystretch}{1.10}
    \begin{tabular*}{\columnwidth}{@{\extracolsep{\fill}}clccc@{}}
        \toprule[1.0pt]
        \textbf{Dataset} & \textbf{Configuration} & \textbf{SRCC} & \textbf{PLCC} & \textbf{KRCC} \\
        \midrule[0.4pt]
        \multirow{4}{*}{Fieldwork}
        & 1+BG & 0.900 & 0.907 & 0.849 \\
        & 3+BG & \textcolor{red}{\textbf{0.927}} & 0.914 & \textcolor{red}{\textbf{0.869}} \\
        & 7+BG & 0.912 & \textcolor{red}{\textbf{0.915}} & 0.844 \\
        & 11+BG & 0.914 & 0.904 & 0.854 \\
        \midrule[0.35pt]
        \multirow{4}{*}{Lab}
        & 1+BG & 0.620 & 0.671 & 0.480 \\
        & 3+BG & 0.692 & 0.699 & 0.541 \\
        & 7+BG & 0.772 & 0.674 & 0.600 \\
        & 11+BG & \textcolor{red}{\textbf{0.799}} & \textcolor{red}{\textbf{0.728}} & \textcolor{red}{\textbf{0.639}} \\
        \midrule[0.35pt]
        \multirow{4}{*}{LLFF}
        & 1+BG & \textcolor{red}{\textbf{0.817}} & \textcolor{red}{\textbf{0.817}} & \textcolor{red}{\textbf{0.683}} \\
        & 3+BG & 0.780 & 0.744 & 0.611 \\
        & 7+BG & 0.794 & 0.768 & 0.656 \\
        & 11+BG & 0.802 & 0.815 & 0.656 \\
        \bottomrule[1.0pt]
    \end{tabular*}
    \endgroup
\end{table}

{\bf{The impact of the number of rendered subjects:}} We vary the maximum number of retained foreground subjects $N$ over $\{1, 3, 7, 11\}$. The remaining regions are grouped into a single background region, which is always retained. We denote each configuration by $N+\mathrm{BG}$.

As shown in Table~\ref{tab6}, the effect of increasing $N$ varies across datasets. On Lab, SRCC increases from 0.620 to 0.799, and $11+\mathrm{BG}$ achieves the best results on all three metrics. On LLFF, all three metrics peak at $1+\mathrm{BG}$. On Fieldwork, $3+\mathrm{BG}$ yields the highest SRCC and KRCC, while $7+\mathrm{BG}$ yields the highest PLCC. Retaining more objects can help isolate local quality cues, but some additional regions may be redundant or poorly grouped. With fewer retained objects, more scene content is captured by the background representation, which can still provide sufficient quality cues on some datasets. For the main comparison in Table~\ref{tabmain}, we use $7+\mathrm{BG}$ across all datasets. This setting allows multiple regions to be modeled separately while keeping the region sequence short and the evaluation configuration consistent.

\begin{figure}[tbp]
    \centering
    \includegraphics[width=0.5\textwidth]{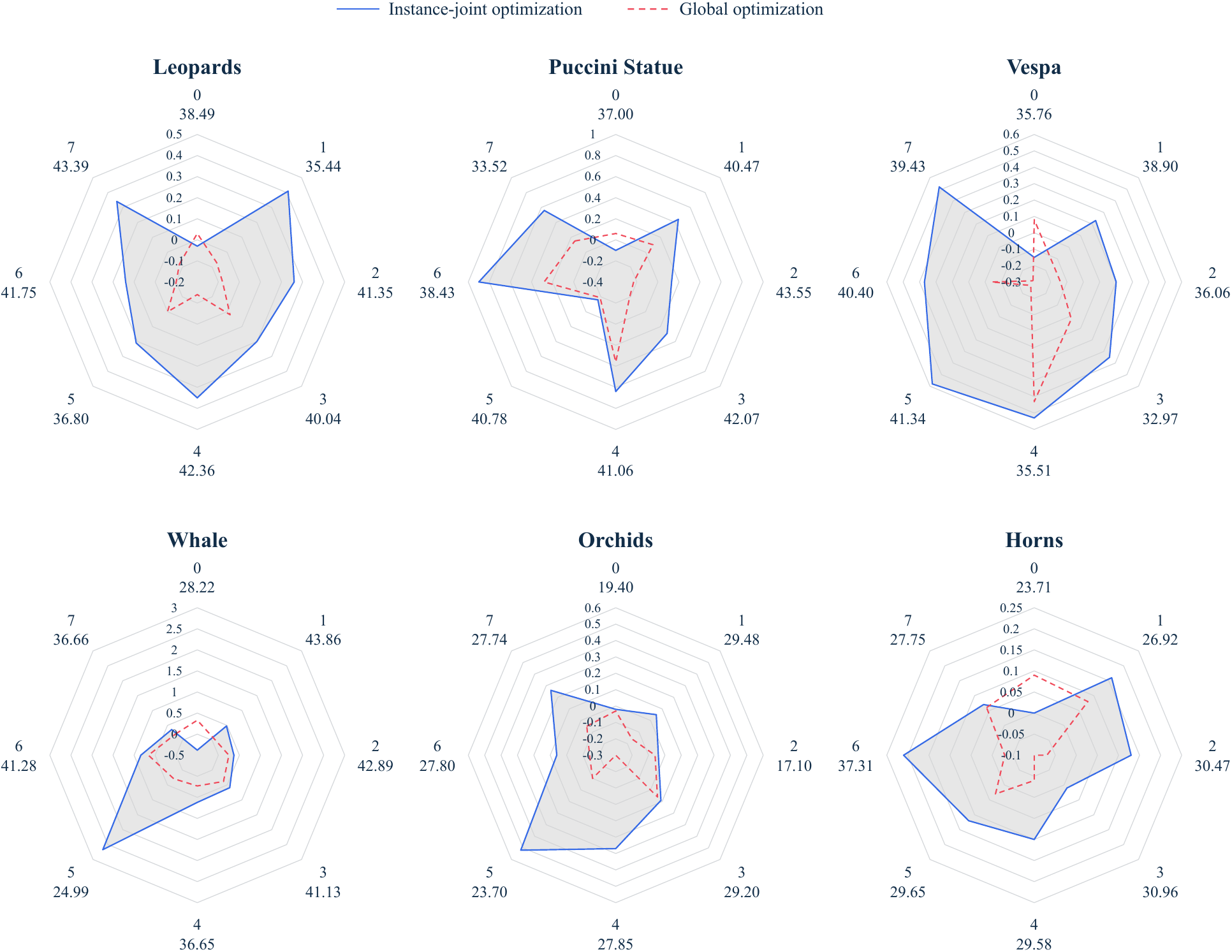}
    \caption{Optimization Comparison between Whole-scene and Inter-instance in six Scenes. The six radar charts compare the variations of the PSNR baseline across two optimization strategies. ID 0 denotes the aggregated background, and IDs 1–7 denote foreground instances as rendered subjects with baseline PSNR at 30,000 training steps below each ID.}
    \label{Fig_7_Cov}
\end{figure}

\subsection{Optimization Comparison between Whole-scene and Inter-instance}
The results of optimization comparison are shown in Fig. \ref{Fig_7_Cov}, including the changes in PSNR in each instance under the same further 5,000 iterations for whole-scene optimization, the original 3D-GS optimization, and inter-instance optimization, with instance numbers consistent with the preceding text. Across the six scenes, Inter-instance optimization yields a larger foreground PSNR gain than whole-scene optimization for 41 of the 42 instances. The mean difference is 0.35 dB in the range 0.00 to 2.38 dB. These results indicate that the gains caused by the grouping and optimization of instances exceed those of whole-scene optimization. For the aggregated background, whole-scene optimization performs better in most scenes, whereas inter-instance optimization yields smaller changes, with slight drops in some scenes. However, the slight degradation in the background PSNR metric reflects the impact of local optimization on other parts, which supports the two general principles proposed at the beginning of this paper. More comparison results of scenes are described in the supplementary material section VI Appendix part B.

\section{Conclusion}
We present OVSQA, a no-reference framework for NVS scene quality assessment that addresses spatial–angular quality dilution through hierarchical object–view–scene modeling. OVSQA adaptively fuses object-level and base view representations and uses distribution-aware scene aggregation to capture localized degradation and quality variations across viewpoints. Experiments on five datasets show strong agreement with subjective judgments and leading performance among the evaluated IQA, VQA, and SQA methods. Qualitative results show that scene-level supervision alone supports region-specific quality estimates and differentiated view weights, providing finer-grained quality feedback within a scene.

The predicted object quality also guides the selection of the instance for Gaussian optimization. Under the same additional iteration budget, instance-level optimization generally yields larger foreground PSNR gains than whole-scene optimization, illustrating how OVSQA can guide targeted reconstruction refinement. Future work will explore more robust region grouping, adaptive instance selection, and quality-guided budget allocation to balance local refinement with overall scene fidelity.

\bibliographystyle{IEEEtran}
\bibliography{IEEEtran}

\end{document}